\documentclass[letterpaper]{article} 
\usepackage{aaai2027}  
\usepackage[hyphens]{url}  
\usepackage{graphicx} 
\usepackage{natbib}  
\usepackage{caption} 
\usepackage{algorithm}
\usepackage{algorithmic}
\usepackage{amsmath}
\usepackage{amssymb}
\usepackage{multirow}
\usepackage{array}
\usepackage{makecell}
\usepackage{pifont}

\newcommand{\cmark}{\ding{51}}
\newcommand{\xmark}{\ding{55}}
\usepackage{newfloat}
\usepackage{listings}
\DeclareCaptionStyle{ruled}{labelfont=normalfont,labelsep=colon,strut=off} 
\floatstyle{ruled}
\newfloat{listing}{tb}{lst}{}
\floatname{listing}{Listing}

\usepackage{booktabs}

\title{Riemannian Orthogonal Residual Updates with Radial Forgetting for Deep Neural Networks}
\author{
    Binghao Ye\textsuperscript{\rm 1,2},
    Wenjuan Li\textsuperscript{\rm 3,4},
    Bing Li\textsuperscript{\rm 3,4,5,6},
    Haifeng Wang\textsuperscript{\rm 1,7},
    Dong Liang\textsuperscript{\rm 1,7}\corresponding,
    Kun Shang\textsuperscript{\rm 1,7}\corresponding,
}
\affiliations{
    \textsuperscript{\rm 1}Shenzhen Institutes of Advanced Technology, Chinese Academy of Sciences\\
    \textsuperscript{\rm 2}University of Chinese Academy of Sciences\\
    \textsuperscript{\rm 3}State Key Laboratory of Multimodal Artificial Intelligence Systems, CASIA\\
    \textsuperscript{\rm 4}Beijing Key Laboratory of Super Intelligent Security of Multi-Modal Information\\
    \textsuperscript{\rm 5}School of Artificial Intelligence, University of Chinese Academy of Sciences\\
    \textsuperscript{\rm 6}PeopleAI Inc.\\
    \textsuperscript{\rm 7}Guangdong Provincial Key Laboratory of Multimodality Non-Invasive Brain-Computer Interfaces\\

    \{bh.ye, dong.liang, kun.shang\}@siat.ac.cn
}

\begin{document}

\maketitle

\begin{abstract}
Residual connections are fundamental to modern deep neural networks, yet their standard additive form merges the module output with the shortcut feature without considering their directional relationship. Repeated accumulation of components parallel to the shortcut feature may introduce directional redundancy and limit the expressive capacity of the network. To address this issue, we propose Riemannian Orthogonal Residual (ROR) with radial forgetting, which jointly regulates newly introduced directions and shortcut information. Specifically, ROR constructs a Riemannian metric from multiscale group-wise magnitude statistics. The metric characterizes feature anisotropy and appropriately defines orthogonality between the module output and the shortcut feature. ROR then retains only the metric-orthogonal component of the module output, enabling each layer to learn richer representations. Furthermore, depth-dependent radial forgetting progressively attenuates the shortcut feature. This preserves training stability while allowing orthogonal updates to induce larger directional changes in deeper layers and reshape the representation more effectively, enhancing the modeling capacity of the network. Our method readily extends to both convolutional and Transformer architectures. Extensive experiments across multiple architectures and datasets demonstrate the effectiveness of our method. For example, on ImageNet-1k, our method achieves 78.33\% top-1 accuracy with ViT-B, outperforming the standard residual connection by 5.06\%.
\end{abstract}

\begin{links}
    \link{Code}{https://github.com/ybh-siat/Riemannian-Orthogonal-Residual}
\end{links}

\section{Introduction}

Residual connections~\cite{he2016deep} have become a foundational component of modern deep neural networks. By introducing identity shortcuts, they substantially ease the optimization of deep architectures and support the direct propagation of information and gradients across many layers~\cite{veit2016residual,balduzzi2017shattered,zaeemzadeh2018norm}. Originally introduced in convolutional neural networks~\cite{he2016deep,he2016identity}, residual connections have since become a standard architectural component in Vision Transformers~\cite{dosovitskiy2020image,liu2021swin,zhang2024residual}, large language models~\cite{vaswani2017attention,touvron2023llama,liu2024deepseek}, and diffusion models~\cite{dhariwal2021diffusion,rombach2022high}. Their simple additive formulation has played a central role in scaling neural networks to greater depth, making the design of residual connections an important architectural problem in contemporary deep learning.

Despite their effectiveness, conventional residual connections typically employ a direct additive update, in which the full module output is merged with the shortcut feature. Relative to the shortcut feature, the module output can be decomposed into a parallel component and an orthogonal component. The parallel component rescales the existing direction, whereas the orthogonal component introduces complementary directional information. As network depth increases, both components are repeatedly accumulated in the shortcut feature~\cite{jastrzkebski2017residual,greff2016highway}. However, we believe that greater emphasis should be placed on introducing novel directions rather than repeatedly modulating directions already present in the shortcut feature, as the latter may limit the modeling capacity of deeper modules. Therefore, residual connections should not only preserve a shortcut path for stable optimization, but also appropriately regulate the directional relationship between the shortcut feature and the module output.

To address this issue, we first recognize that appropriately defining parallel and orthogonal directions in a high-dimensional feature space is essential. We therefore propose Riemannian Orthogonal Residual (ROR), which constructs a representation-dependent adaptive metric from multiscale group-wise magnitude statistics. By characterizing feature anisotropy, the metric appropriately defines orthogonality between the module output and the shortcut feature. ROR then retains only the metric-orthogonal component of the module output, encouraging each layer to introduce complementary directions. We further introduce depth-dependent radial forgetting, which maintains a stronger shortcut in shallow layers for stable optimization and progressively attenuates the shortcut feature with depth. This allows orthogonal updates to induce larger directional changes in deeper layers, thereby enhancing the modeling capacity of the network. The resulting formulation introduces can be directly applied to both convolutional and Transformer architectures. Our main contributions are summarized as follows:

\begin{itemize}

\item We propose Riemannian Orthogonal Residual (ROR), which introduces a representation-dependent adaptive metric to appropriately define orthogonality in high-dimensional feature spaces and retains the resulting metric-orthogonal component to introduce complementary directions.

\item We introduce depth-dependent radial forgetting, which maintains stronger shortcut propagation in shallow layers for stable optimization and progressively attenuates the shortcut feature with depth, allowing orthogonal updates to induce larger directional changes in deeper layers.

\item Extensive experiments across convolutional and Transformer architectures on multiple image classification benchmarks demonstrate consistent improvements over standard linear residual connections and existing residual update methods.

\end{itemize}

\section{Related works}

Residual connections facilitate the optimization of deep networks by providing identity shortcuts for information and gradient propagation~\cite{he2016deep,he2016identity}. Subsequent studies have refined residual architectures from different perspectives. Fixup enables normalization-free residual learning through depth-aware initialization~\cite{zhang2019fixup}, while ReZero introduces zero-initialized learnable coefficients to control the contribution of residual branches during training~\cite{bachlechner2021rezero}. LayerScale applies learnable channel-wise scaling to stabilize deep Vision Transformers~\cite{touvron2021going}, and DeepNorm combines residual scaling with specialized initialization to train very deep Transformers~\cite{wang2024deepnet}. Entangled Residual Mappings further replace identity shortcuts with structured linear transformations to impose architectural inductive biases~\cite{lechner2022entangled}. These approaches primarily improve optimization by modifying the initialization, scaling, normalization, or structure of residual connections, without explicitly modeling the directional relationship between the shortcut feature and the module output.

Orthogonality has been widely explored in deep learning through orthogonal parameterization, feature decorrelation, whitening, and manifold-based optimization~\cite{cisse2017parseval,bansal2018can,desjardins2015natural,huang2018decorrelated,li2020efficient}. These methods typically impose orthogonality on transformation matrices or encourage decorrelation among feature channels. More recently, Orthogonal Residual Update (ORU) explicitly models the directional relationship between the shortcut feature and the module output by retaining only the Euclidean-orthogonal component~\cite{oh2026revisiting}. However, high-dimensional representations in deep networks often exhibit anisotropic and layer-dependent statistics~\cite{ethayarajh2019contextual,godey2024anisotropy,ortiz2020neural}. A fixed Euclidean inner product assigns the same geometric importance to all feature dimensions, allowing feature groups with larger magnitudes to dominate the projection and causing the resulting decomposition to reflect numerical magnitudes rather than the underlying feature geometry. In contrast, we revisit residual orthogonality from a Riemannian perspective, enabling more suitable orthogonal updates in high-dimensional feature spaces.

\section{Preliminaries}

Residual networks update a representation by combining an identity shortcut with the output of a transformation module. In the original ResNet, a nonlinear activation is applied after residual addition, which can be written as
\begin{equation}
X_{n+1}
=
\rho\bigl(X_n+f_n(X_n)\bigr),
\end{equation}
where $X_n\in\mathbb{R}^{M\times d}$ denotes the input representation at the $n$-th layer, $d$ denotes the feature dimension, and $M$ denotes the number of feature vectors. Specifically, $M$ denotes the number of spatial locations for a CNN feature map and the number of tokens for a Transformer representation. Moreover, $f_n$ denotes the transformation module at the $n$-th layer, and $\rho$ denotes the activation function.

ResNetV2 instead places normalization and activation before the transformation module, yielding the pre-activation formulation
\begin{equation}
X_{n+1}
=
X_n+f_n\bigl(\sigma(X_n)\bigr),
\label{eq:preactivation_residual}
\end{equation}
where $\sigma$ denotes the normalization and activation operations preceding $f_n$. This pre-transformation residual form is also widely adopted in modern deep architectures. We therefore use Eq.~\eqref{eq:preactivation_residual} as the canonical residual formulation in the following analysis.

Under this paradigm, Orthogonal Residual Update (ORU)~\cite{oh2026revisiting} uses the standard Euclidean inner product to decompose the module output into components parallel and orthogonal to the shortcut feature:
\begin{equation}
f_n\bigl(\sigma(X_n)\bigr)
=
f_{\parallel,n}^{\mathrm E}
+
f_{\perp,n}^{\mathrm E}.
\end{equation}

The decomposition is performed independently for each feature vector. Let $X_{n,i}\in\mathbb{R}^{d}$ denote the $i$-th feature vector of $X_n$, and let $f_{n,i}\in\mathbb{R}^{d}$ denote the corresponding feature vector of $f_n(\sigma(X_n))$, where $i=1,\ldots,M$. The parallel component of $f_{n,i}$ with respect to $X_{n,i}$ is
$
f_{\parallel,n,i}^{\mathrm E}
=
\frac{
X_{n,i}^{\top}f_{n,i}
}{
X_{n,i}^{\top}X_{n,i}+\epsilon
}
X_{n,i},
$
and the orthogonal component is
$
f_{\perp,n,i}^{\mathrm E}
=
f_{n,i}
-
f_{\parallel,n,i}^{\mathrm E}.
$

The constant $\epsilon>0$ is introduced for numerical stability, such that
$
X_{n,i}^{\top}f_{\perp,n,i}^{\mathrm E}
\approx 0.
$
ORU retains only the orthogonal component to encourage directional changes relative to the shortcut feature. Its residual
update is therefore given by
\begin{equation}
X_{n+1}
=
X_n+f_{\perp,n}^{\mathrm E}.
\end{equation}

\begin{figure*}[ht]
\centering
\includegraphics[width=1.0\linewidth]{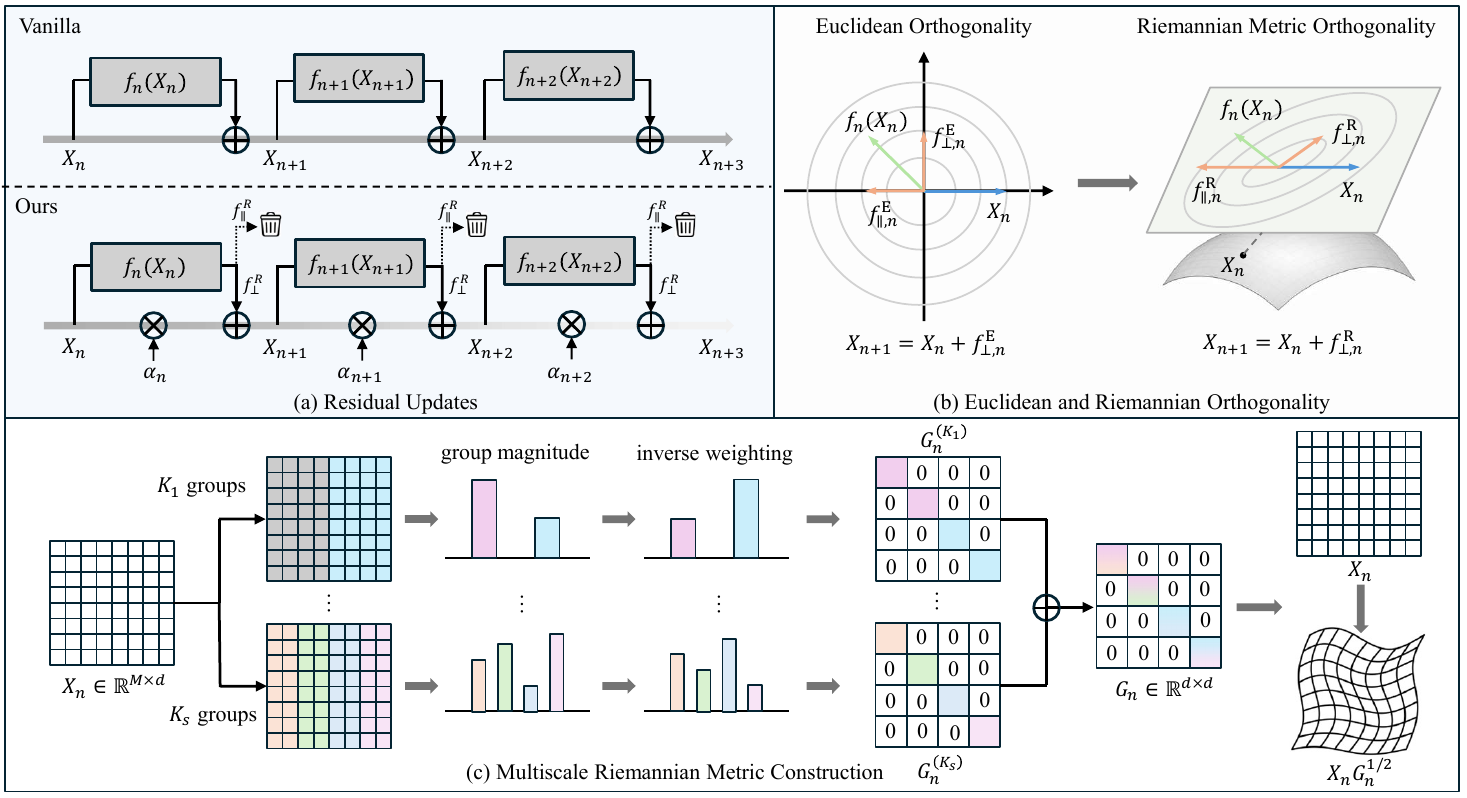}
\caption{Overview of the proposed method.
(a) Vanilla residual updates and our residual formulation with metric-orthogonal updates and depth-dependent shortcut attenuation. $\sigma$ is omitted for clarity.
(b) Euclidean and Riemannian metrics induce different notions of orthogonality between the transformation output and the shortcut representation.
(c) Construction of $G_n$ from multiscale group-wise magnitude statistics via inverse-magnitude weighting and linear aggregation.}
\label{fig:method_overview}
\end{figure*}

\section{Method}

The Euclidean decomposition measures directional alignment using a fixed inner product, assigning the same geometric weight to all feature dimensions. However, deep representations are generally anisotropic, and different feature dimensions may exhibit substantially different numerical magnitudes. Consequently, dimensions with larger magnitudes can dominate the Euclidean projection, causing the measured alignment to reflect magnitude differences rather than the underlying directional relationship.

\subsection{Riemannian Residual Geometry}

To address this limitation, as shown in Figure~\ref{fig:method_overview}(b), we view the residual feature space as a Riemannian space equipped with a representation-dependent metric. Specifically, the representation $X_n$ determines a symmetric positive-definite metric tensor
\begin{equation}
G_n
=
G(X_n)
\in\mathbb{R}^{d\times d},
\qquad
G_n\succ 0,
\label{eq:riemannian_metric}
\end{equation}
which defines the local geometry of the feature space at the $n$-th layer. Under this metric, the components of $f_{n,i}$ parallel and orthogonal to $X_{n,i}$ are given by
\begin{equation}
\begin{aligned}
f_{\parallel,n,i}^{\mathrm R}
&=
\frac{
X_{n,i}^{\top}G_n f_{n,i}
}{
X_{n,i}^{\top}G_n X_{n,i}+\epsilon
}
X_{n,i},
\\
f_{\perp,n,i}^{\mathrm R}
&=
f_{n,i}-f_{\parallel,n,i}^{\mathrm R}.
\end{aligned}
\label{eq:metric_orthogonal}
\end{equation}

Central to our method is the construction of $G_n$ to capture the dimension-wise magnitude imbalance of the current representation. However, a fully dense metric is computationally expensive and difficult to estimate reliably from intermediate representations. We therefore construct a structured block-diagonal metric from multiscale group-wise magnitude statistics of $X_n$. As shown in Figure~\ref{fig:method_overview}(c), for a grouping scale $K$, we partition the feature dimension into $K$ contiguous and non-overlapping groups: 
$
\mathcal{G}^{(K)}
=
\left\{
\mathcal{G}^{(K)}_1,\ldots,
\mathcal{G}^{(K)}_K
\right\}.
$

For the $k$-th group $\mathcal{G}^{(K)}_k$, we compute its mean squared magnitude across all feature vectors:
\begin{equation}
m_{n,k}^{(K)}
=
\frac{1}
{M\left|\mathcal{G}^{(K)}_k\right|}
\sum_{i=1}^{M}
\sum_{c\in\mathcal{G}^{(K)}_k}
X_{n,i,c}^{2}.
\label{eq:group_magnitude}
\end{equation}

Based on these magnitude statistics, we assign each group an inverse-magnitude weight:
\begin{equation}
w_{n,k}^{(K)}
=
\left(
m_{n,k}^{(K)}+\epsilon
\right)^{-q},
\qquad q>0,
\label{eq:inverse_magnitude}
\end{equation}
where $q$ controls the strength of magnitude compensation. We normalize the weights to have unit mean:
\begin{equation}
\widehat{w}_{n,k}^{(K)}
=
\frac{
w_{n,k}^{(K)}
}{
\frac{1}{K}
\sum_{j=1}^{K}w_{n,j}^{(K)}
}.
\label{eq:metric_normalization}
\end{equation}

Because statistics estimated from intermediate representations may be noisy, we interpolate between the estimate and the Euclidean metric:
\begin{equation}
g_{n,k}^{(K)}
=
(1-\rho)
+
\rho\widehat{w}_{n,k}^{(K)},
\label{eq:metric_shrinkage}
\end{equation}
where $\rho\in[0,1]$ controls the degree of geometric adaptation. The metric at scale $K$ is then defined as
\begin{equation}
G_n^{(K)}
=
\operatorname{BlockDiag}\bigl(
g_{n,1}^{(K)}
I_{\left|\mathcal{G}^{(K)}_1\right|},
\ldots,
g_{n,K}^{(K)}
I_{\left|\mathcal{G}^{(K)}_K\right|}
\bigr).
\label{eq:single_scale_metric}
\end{equation}

Since $g_{n,k}^{(K)}>0$, the resulting metric $G_n^{(K)}$ is symmetric positive definite. A single grouping scale involves a trade-off between estimation stability and geometric resolution. Coarse groups provide more stable estimates, whereas fine groups capture more localized magnitude variations. We therefore combine multiple grouping scales $\mathcal{K}=\{K_1,\ldots,K_s\}$ as
\begin{equation}
G_n
=
\sum_{K\in\mathcal{K}}
G_n^{(K)}.
\label{eq:multiscale_metric}
\end{equation}

The resulting metric reduces the dominance of dimensions with larger magnitudes by reweighting all feature dimensions according to group-wise magnitude statistics measured at multiple scales. Accordingly, the metric-orthogonal residual
update becomes
\begin{equation}
X_{n+1}
=
X_n+f_{\perp,n}^{\mathrm R}.
\label{eq:metric_residual_update}
\end{equation}

\begin{figure}[t]
\centering
\includegraphics[width=1.0\linewidth]{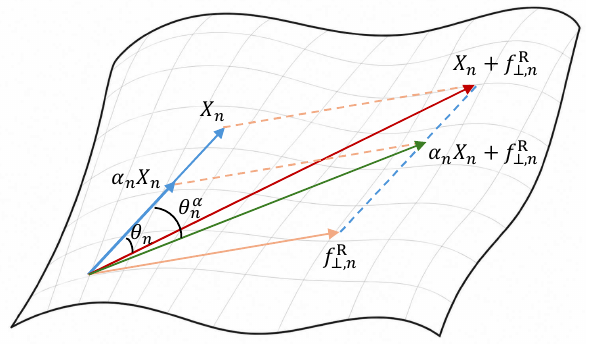}
\caption{
Attenuating $X_n$ to $\alpha_nX_n$ increases the turning angle from $\theta_n$ to $\theta_n^\alpha$ (index $i$ omitted).
}
\label{fig:radial_forgetting}
\end{figure}

\subsection{Radial Forgetting}

The metric-orthogonal update regulates the direction introduced by the transformation module. However, Eq.~\eqref{eq:metric_residual_update} still propagates the full $X_n$, whose magnitude determines how strongly the orthogonal component can change the resulting representation direction. For clarity, we omit the numerical stabilizer $\epsilon$ in the following geometric analysis. For each feature vector, metric orthogonality gives
$
X_{n,i}^{\top}G_n f_{\perp,n,i}^{\mathrm R}
=
0.
$

Let $\theta_{n,i}$ denote the angle between $X_{n,i}$ and $X_{n+1,i}$ under the metric $G_n$. The resulting turning angle satisfies
\begin{equation}
\tan\theta_{n,i}
=
\frac{
\left\|f_{\perp,n,i}^{\mathrm R}\right\|_{G_n}
}{
\left\|X_{n,i}\right\|_{G_n}
},
\qquad
\left\|v\right\|_{G_n}
=
\sqrt{v^\top G_n v},
\label{eq:original_turning_angle}
\end{equation}
where $v\in\mathbb{R}^{d}$ denotes a feature vector, such as $X_{n,i}$ or $f_{\perp,n,i}^{\mathrm R}$. Therefore, for a fixed orthogonal update, a larger inherited component produces a smaller turning angle, limiting its ability to reshape the representation, as illustrated in Figure~\ref{fig:radial_forgetting}.

To preserve training stability while increasing the directional effect of orthogonal updates in deeper layers, we introduce depth-dependent radial forgetting, as shown in Figure~\ref{fig:method_overview}(a), by progressively attenuating the shortcut representation. The resulting residual update is formulated as

\begin{equation}
X_{n+1}
=
\alpha_n X_n
+
f_{\perp,n}^{\mathrm R},
\qquad
\alpha_n\in(0,1].
\label{eq:unified_update}
\end{equation}

For fixed $X_{n,i}$ and $f_{\perp,n,i}^{\mathrm R}$, the corresponding turning angle becomes
\begin{equation}
\tan\theta_{n,i}^{\alpha}
=
\frac{
\left\|f_{\perp,n,i}^{\mathrm R}\right\|_{G_n}
}{
\alpha_n\left\|X_{n,i}\right\|_{G_n}
}.
\label{eq:attenuated_turning_angle}
\end{equation}

When $\alpha_n<1$, we have $\theta_{n,i}^{\alpha}>\theta_{n,i}$. Radial forgetting therefore allows the same orthogonal update to induce a larger directional change.

We adopt a linear decay schedule~\cite{zhang2024residual}:
\begin{equation}
\alpha_n
=
1-
\frac{n}{L-1}
\left(1-\alpha_{\min}\right),
\qquad
n=0,\ldots,L-1,
\label{eq:alpha_schedule}
\end{equation}
where $L$ denotes the total number of residual blocks, $\alpha_0=1$, and $\alpha_{L-1}=\alpha_{\min}$.

\begin{table*}[ht]
\centering
\caption{
Top-1 accuracy (\%) on four benchmarks. Best results for each model--dataset pair are in bold.
}
\label{tab:main_results}
\begin{tabular}{llcccc}
\toprule
\textbf{Architecture}
& \textbf{Residual Update}
& \textbf{CIFAR-10}
& \textbf{CIFAR-100}
& \textbf{Tiny-ImageNet}
& \textbf{ImageNet-1k} \\
\midrule

\multirow{3}{*}{ViT-S}
& Linear
& 89.82\scriptsize{$\pm$0.34}
& 71.92\scriptsize{$\pm$0.24}
& 51.30\scriptsize{$\pm$0.40}
& 70.76\scriptsize{$\pm$0.26} \\

& ORU
& 90.61\scriptsize{$\pm$0.21}
& 73.86\scriptsize{$\pm$0.31}
& 52.57\scriptsize{$\pm$0.71}
& 72.53\scriptsize{$\pm$0.49} \\

& Ours
& \textbf{90.86}\scriptsize{$\pm$0.23}
& \textbf{74.81}\scriptsize{$\pm$0.27}
& \textbf{54.37}\scriptsize{$\pm$0.62}
& \textbf{73.45}\scriptsize{$\pm$0.28} \\

\midrule

\multirow{3}{*}{ViT-B}
& Linear
& 87.28\scriptsize{$\pm$0.41}
& 68.25\scriptsize{$\pm$0.88}
& 55.29\scriptsize{$\pm$0.71}
& 73.27\scriptsize{$\pm$0.58} \\

& ORU
& 91.93\scriptsize{$\pm$0.08}
& 75.07\scriptsize{$\pm$0.43}
& 57.87\scriptsize{$\pm$0.37}
& 77.05\scriptsize{$\pm$0.21} \\

& Ours
& \textbf{92.64}\scriptsize{$\pm$0.12}
& \textbf{75.73}\scriptsize{$\pm$0.39}
& \textbf{58.76}\scriptsize{$\pm$0.43}
& \textbf{78.33}\scriptsize{$\pm$0.18} \\

\midrule

\multirow{3}{*}{ResNetV2-18}
& Linear
& 95.06\scriptsize{$\pm$0.15}
& 77.67\scriptsize{$\pm$0.28}
& 62.04\scriptsize{$\pm$0.29}
& -- \\

& ORU
& 95.26\scriptsize{$\pm$0.12}
& 77.87\scriptsize{$\pm$0.27}
& 62.65\scriptsize{$\pm$0.14}
& -- \\

& Ours
& \textbf{95.55}\scriptsize{$\pm$0.12}
& \textbf{78.34}\scriptsize{$\pm$0.20}
& \textbf{62.84}\scriptsize{$\pm$0.26}
& -- \\

\midrule

\multirow{3}{*}{ResNetV2-34}
& Linear
& 95.49\scriptsize{$\pm$0.09}
& 78.92\scriptsize{$\pm$0.31}
& 64.61\scriptsize{$\pm$0.24}
& -- \\

& ORU
& 95.75\scriptsize{$\pm$0.13}
& 78.97\scriptsize{$\pm$0.04}
& 65.46\scriptsize{$\pm$0.30}
& -- \\

& Ours
& \textbf{95.85}\scriptsize{$\pm$0.11}
& \textbf{79.15}\scriptsize{$\pm$0.06}
& \textbf{67.38}\scriptsize{$\pm$0.15}
& -- \\

\midrule

\multirow{3}{*}{ResNetV2-50}
& Linear
& 94.75\scriptsize{$\pm$0.09}
& 77.90\scriptsize{$\pm$0.24}
& 63.74\scriptsize{$\pm$0.18}
& -- \\

& ORU
& 94.71\scriptsize{$\pm$0.11}   
& 77.43\scriptsize{$\pm$0.10}
& 64.22\scriptsize{$\pm$0.28}
& -- \\

& Ours
& \textbf{95.42}\scriptsize{$\pm$0.23}
& \textbf{78.90}\scriptsize{$\pm$0.19}
& \textbf{66.08}\scriptsize{$\pm$0.17}
& -- \\

\midrule

\multirow{3}{*}{ResNetV2-101}
& Linear
& 94.86\scriptsize{$\pm$0.05}
& 77.72\scriptsize{$\pm$0.33}
& 63.77\scriptsize{$\pm$0.52}
& -- \\

& ORU
& 94.80\scriptsize{$\pm$0.13}
& 78.50\scriptsize{$\pm$0.26}
& 65.78\scriptsize{$\pm$0.22}
& -- \\

& Ours
& \textbf{95.45}\scriptsize{$\pm$0.19}
& \textbf{78.96}\scriptsize{$\pm$0.22}
& \textbf{66.49}\scriptsize{$\pm$0.33}
& -- \\

\bottomrule
\end{tabular}
\end{table*}

\section{Experiments}

We evaluate the proposed method on CIFAR-10, CIFAR-100~\cite{krizhevsky2009learning}, Tiny-ImageNet~\cite{le2015tiny}, and ImageNet-1k~\cite{deng2009imagenet}. We consider both convolutional and Transformer architectures, including ResNetV2-18/34/50/101~\cite{he2016identity} and ViT-S/B~\cite{dosovitskiy2020image}. Results are reported as the mean and standard deviation of top-1 accuracy over five independent runs. Detailed dataset descriptions and implementation settings are provided in Appendix A.

\subsection{Main Results}

We compare our method with the standard linear residual connection and ORU across Transformer and convolutional architectures. As shown in Table~\ref{tab:main_results}, our method achieves the best accuracy in all 20 evaluated model--dataset pairs, demonstrating consistent effectiveness across different architectures, model sizes, and dataset scales.

On CIFAR-10, our method achieves an accuracy of 92.64\% with ViT-B, outperforming Linear and ORU by 5.36\% and 0.71\%, respectively. Consistent gains are also observed across all ResNetV2 architectures, from ResNetV2-18 to ResNetV2-101.

On CIFAR-100, our method achieves accuracies of 74.81\% and 75.73\% with ViT-S and ViT-B, exceeding Linear by 2.89\% and 7.48\%, and ORU by 0.95\% and 0.66\%, respectively. For convolutional architectures, ResNetV2-50 with our method reaches an accuracy of 78.90\%, compared with 77.90\% for Linear and 77.43\% for ORU.

On Tiny-ImageNet, our method achieves accuracies of 54.37\% and 58.76\% with ViT-S and ViT-B, outperforming Linear by 3.07\% and 3.47\%, and ORU by 1.80\% and 0.89\%, respectively. Our ResNetV2-34 reaches an accuracy of 67.38\%, exceeding Linear and ORU by 2.77\% and 1.92\%, respectively.

On ImageNet-1k, our method achieves 73.45\% with ViT-S and 78.33\% with ViT-B. These results outperform Linear by 2.69\% and 5.06\%, and ORU by 0.92\% and 1.28\%, respectively. The consistent improvements on ImageNet-1k further demonstrate that our method remains effective when extended to larger-scale image classification.

Overall, these results demonstrate that Riemannian orthogonality and radial forgetting consistently improve performance across Transformer and convolutional architectures, from small-scale benchmarks to ImageNet-1k.

\subsection{Ablation Studies}

We conduct ablation studies on CIFAR-100 using ViT-S. We first evaluate the contributions of representation-dependent Riemannian orthogonality and radial forgetting. We then analyze the effects of the metric hyperparameters, grouping scales, and minimum shortcut strength.

\textbf{Ablation on Riemannian Orthogonality and Radial Forgetting.}
As shown in Table~\ref{tab:component_ablation}, Riemannian orthogonality improves accuracy over linear and ORU by 2.53\% and 0.59\%, respectively. Radial forgetting further improves the Euclidean and Riemannian orthogonal updates from 73.86\% to 74.05\% and from 74.45\% to 74.81\%, respectively. These results confirm the effectiveness of both components.

\begin{table}[t]
\centering
\caption{
Ablation on Riemannian orthogonality and radial forgetting. For ours, we set $q=0.5$, $\rho=0.5$, $\mathcal{K}=\{2,6\}$, and $\alpha_{\min}=0.8$. As radial forgetting targets orthogonal updates, we evaluate it only in orthogonal formulations.
}
\label{tab:component_ablation}
\begin{tabular}{lcc}
\toprule
\textbf{Residual geometry}
& \textbf{Radial forgetting}
& \textbf{Accuracy (\%)} \\
\midrule
Linear
& \xmark
& 71.92 \\
Euclidean
& \xmark
& 73.86 \\
Euclidean
& \cmark
& 74.05 \\
Riemannian
& \xmark
& 74.45 \\
Riemannian
& \cmark
& \textbf{74.81} \\
\bottomrule
\end{tabular}
\end{table}

\textbf{Ablation on Riemannian Metric Hyperparameters $q$ and $\rho$.}
The exponent $q$ controls the strength of inverse-magnitude weighting, whereas $\rho$ controls the interpolation between the estimated Riemannian metric and the Euclidean metric. As shown in Table~\ref{tab:q_rho_ablation}, the best accuracy of 74.13\% is obtained with $q=0.5$ and $\rho=0.5$. At $q=0.5$, increasing $\rho$ to $1$ reduces the accuracy to 73.60\%. In contrast, for the other values of $q$, the fully adaptive metric generally outperforms the partially shrunk metric, indicating that $q$ and $\rho$ jointly control the degree of geometric adaptation. Overall, moderate inverse-magnitude weighting with partial shrinkage achieves the best performance. We use $q=0.5$ and $\rho=0.5$ as the default setting.

\begin{table}[t]
\centering
\caption{
Ablation on the Riemannian metric hyperparameters $q$ and $\rho$. We set $\mathcal{K}=\{6\}$ and disable radial forgetting.
}
\label{tab:q_rho_ablation}
\setlength{\tabcolsep}{16pt}
\begin{tabular}{ccc}
\toprule
\textbf{$q$}
& \textbf{$\rho$}
& \textbf{Accuracy (\%)} \\
\midrule
0.25 & 0.5 & 73.62 \\
0.25 & 1.0 & 74.01 \\
0.50 & 0.5 & \textbf{74.13} \\
0.50 & 1.0 & 73.60 \\
0.75 & 0.5 & 73.26 \\
0.75 & 1.0 & 73.93 \\
1.00 & 0.5 & 73.79 \\
1.00 & 1.0 & 73.98 \\
\bottomrule
\end{tabular}
\end{table}

\begin{table}[t]
\centering
\caption{Ablation on grouping scales. We set $q=0.5$ and $\rho=0.5$, and disable radial forgetting.}
\label{tab:multiscale_grouping}
\begin{tabular}{cc|cc}
\toprule
\multicolumn{2}{c|}{\textbf{Single Scale}}
& \multicolumn{2}{c}{\textbf{Multiple Scales}} \\
$\mathcal{K}$ & Accuracy (\%)
& $\mathcal{K}$ & Accuracy (\%) \\
\midrule
$\{1\}$   & 73.86
& $\{2,4\}$    & 73.93 \\

$\{2\}$   & 74.11
& $\{2,6\}$    & \textbf{74.45} \\

$\{4\}$   & 73.97
& $\{2,8\}$    & 74.01 \\

$\{6\}$   & 74.13
& $\{4,6\}$    & 73.79 \\

$\{8\}$   & 73.88
& $\{2,24\}$   & 73.75 \\

$\{24\}$  & 73.14
& $\{2,4,6\}$  & 73.40 \\

$\{384\}$ & 73.68
& $\{2,8,24\}$ & 74.02 \\
\bottomrule
\end{tabular}
\end{table}

\textbf{Ablation on Grouping Scales.} Table~\ref{tab:multiscale_grouping} examines the effect of different grouping configurations. Among the single-scale settings, $K=6$ achieves the best accuracy of 74.13\%. In contrast, finer grouping scales, such as $K=24$ and $K=384$, result in lower accuracy. This indicates that a moderate grouping granularity balances estimation stability and localized anisotropy modeling. For the multiscale settings, $\mathcal{K}=\{2,6\}$ further improves the accuracy to 74.45\%. This suggests that combining group-wise statistics at multiple granularities provides a more comprehensive characterization of representation anisotropy by integrating stable estimates from coarser groups with more localized magnitude variations captured by finer groups. However, adding more scales does not necessarily improve performance, as $\mathcal{K}=\{2,4,6\}$ achieves only $73.40\%$. These results show that the effectiveness of multiscale grouping depends on the selected grouping scales rather than simply their number. We use $\mathcal{K}=\{2,6\}$ as the default grouping configuration.

\begin{figure}[t]
\centering
\includegraphics[width=1.0\linewidth]{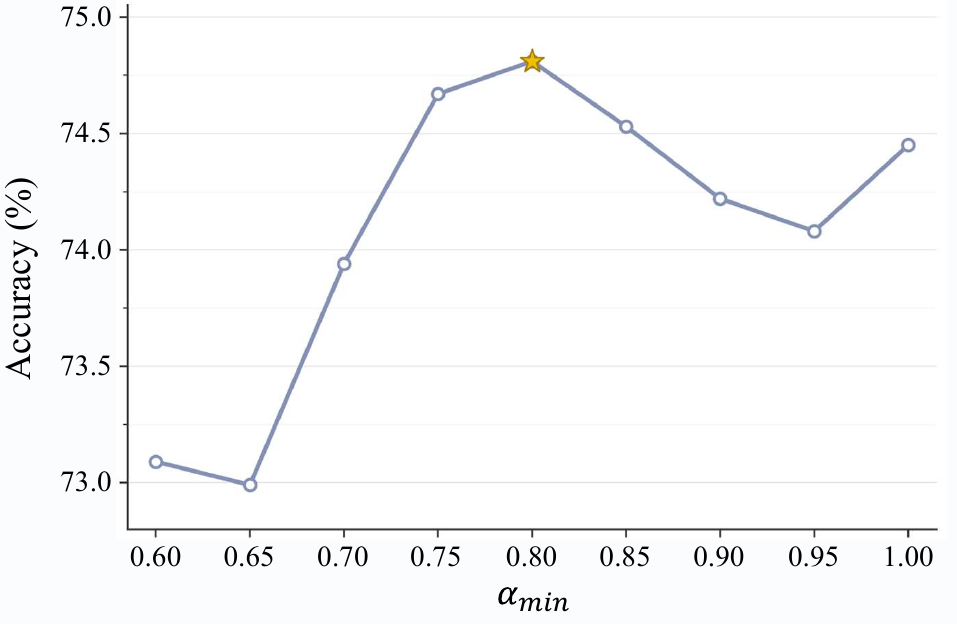}
\caption{
Ablation on the minimum shortcut strength $\alpha_{\min}$. We set $q=0.5$, $\rho=0.5$, and $\mathcal{K}=\{2,6\}$.
}
\label{fig:alpha}
\end{figure}

\textbf{Ablation on the Minimum Shortcut Strength $\alpha_{\min}$.}
We study the effect of radial forgetting strength on the proposed method. As shown in Figure~\ref{fig:alpha}, the accuracy increases as $\alpha_{\min}$ changes from $0.6$ to $0.8$, reaching the best result of $74.81\%$, and then decreases as $\alpha_{\min}$ further increases. This trend suggests that overly strong attenuation removes useful inherited information, whereas overly weak attenuation still weakens shortcut propagation relative to no attenuation, but provides an insufficient increase in the directional effect of orthogonal updates to compensate for this loss, thereby leading to degraded performance. Overall, moderate radial forgetting provides the best balance between preserving inherited information and allowing deeper updates to reshape the representation. We set $\alpha_{\min}=0.8$ by default.

\begin{table}[t]
\centering
\caption{
Extension to spiking neural networks on CIFAR-100 and CIFAR10-DVS using MS-ResNet architectures.
}
\label{tab:snn_results}
\begin{tabular}{llcc}
\toprule
\textbf{Dataset}
& \textbf{Model}
& \textbf{$T$}
& \textbf{Accuracy (\%)} \\
\midrule
\multirow{4}{*}{CIFAR-100}
& ResNet19
& 2
& 79.65 \\
& ResNet19 + Ours
& 2
& \textbf{80.98} \\
& ResNet20
& 4
& 73.75 \\
& ResNet20 + Ours
& 4
& \textbf{75.32} \\
\midrule
\multirow{4}{*}{CIFAR10-DVS}
& ResNet20
& 4
& 80.20 \\
& ResNet20 + Ours
& 4
& \textbf{81.10} \\
& ResNet20
& 10
& 81.40 \\
& ResNet20 + Ours
& 10
& \textbf{82.20} \\
\bottomrule
\end{tabular}
\end{table}

\subsection{Extension to Spiking Neural Networks}

To examine the generality of our method beyond conventional artificial neural networks, we further extend it to spiking neural networks (SNNs), often regarded as the third generation of neural networks~\cite{maass1997networks}. We conduct experiments on the static image dataset CIFAR-100 and the event-based neuromorphic dataset CIFAR10-DVS using MS-ResNet architectures~\cite{hu2024advancing} under different time steps $T$.

As shown in Table~\ref{tab:snn_results}, our method consistently improves the performance of SNN across different architectures, datasets, and time steps. On CIFAR-100, it improves ResNet19 from 79.65\% to 80.98\% at $T=2$ and ResNet20 from 73.75\% to 75.32\% at $T=4$. On CIFAR10-DVS, it improves ResNet20 from 80.20\% to 81.10\% at $T=4$ and from 81.40\% to 82.20\% at $T=10$. These results demonstrate that the proposed residual formulation can be effectively extended to spiking neural networks, further highlighting the broad applicability and potential of our method.

\begin{table}[t]
\centering
\caption{
Quantitative analysis of feature--label alignment and class discriminability on CIFAR-100 using ViT-S.
Higher values indicate better representation quality.
}
\label{tab:representation_analysis}
\begin{tabular}{lccc}
\toprule
\textbf{Metric}
& \textbf{Linear}
& \textbf{ORU}
& \textbf{Ours} \\
\midrule
Feature--Label CKA
& 0.366
& 0.336
& \textbf{0.383} \\

Final MLP CKA Gain
& 0.0619
& 0.1182
& \textbf{0.1595} \\

Fisher Eigenvalue Sum
& 103.54
& 113.22
& \textbf{118.70} \\

Fisher Trace Ratio
& 0.7772
& 0.9166
& \textbf{0.9698} \\
\bottomrule
\end{tabular}
\end{table}

\begin{figure}[t]
\centering
\includegraphics[width=1.0\linewidth]{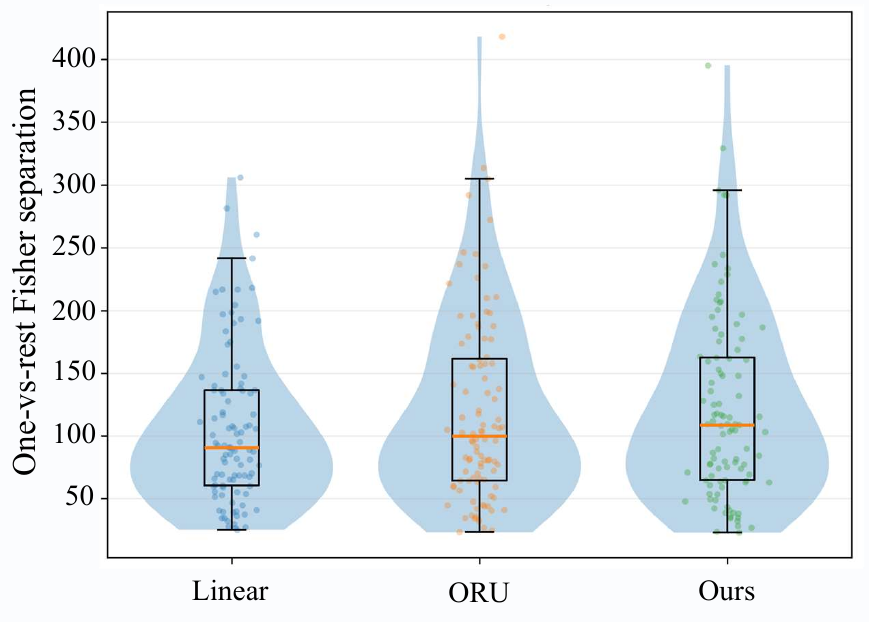}
\caption{
Class-wise one-vs-rest Fisher separation on CIFAR-100 using ViT-S. Our method achieves a higher overall distribution and median separation than Linear and ORU.
}
\label{fig:fisher_separation}
\end{figure}

\subsection{Representation Analysis}

To better understand the performance gains of our method, we analyze feature--label alignment and class discriminability using CKA- and Fisher-based metrics. Feature--Label CKA measures the alignment between learned representations and class labels, while Final MLP CKA Gain evaluates the additional label alignment introduced by the final MLP~\cite{cristianini2001kernel,cortes2012algorithms,kornblith2019similarity}. Fisher Eigenvalue Sum and Fisher Trace Ratio characterize the strength of discriminative directions and the separation between classes, respectively. Moreover, we use class-wise one-vs-rest separation and rank-wise eigenvalue gains to examine discriminability across individual classes and feature directions~\cite{fisher1936use,nie2008trace}. Detailed definitions are provided in Appendix B.

As shown in Table~\ref{tab:representation_analysis}, our method achieves the highest values across all four quantitative metrics. In particular, the higher Feature--Label CKA indicates stronger alignment between the learned representations and class labels, while the larger Final MLP CKA Gain shows that the final MLP introduces more effective label-aligned feature refinement. The improvements in Fisher Eigenvalue Sum and Fisher Trace Ratio further demonstrate that our method learns more discriminative representations with stronger between-class separation relative to within-class variation.

Figure~\ref{fig:fisher_separation} presents the class-wise one-vs-rest Fisher separation. Compared with Linear and ORU, our method shifts the overall distribution toward higher values and achieves the highest median separation. The improvement is observed across a broad range of classes, indicating that the enhanced class discriminability is not driven by only a few classes.

\begin{figure}[t]
\centering
\includegraphics[width=1.0\linewidth]{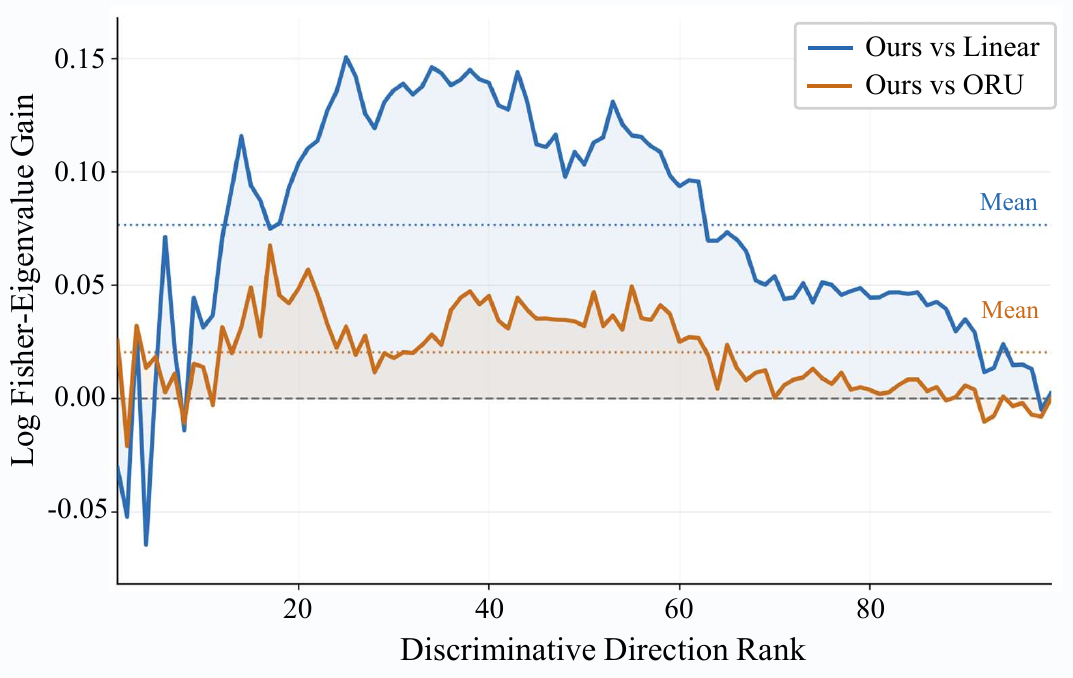}
\caption{
Rank-wise log Fisher-eigenvalue gains of our method over Linear and ORU on CIFAR-100 using ViT-S.
}
\label{fig:fisher_gain}
\end{figure}

Figure~\ref{fig:fisher_gain} presents the rank-wise log Fisher-eigenvalue gains of our method over Linear and ORU. Our method achieves positive gains over Linear across most discriminative directions, with the largest improvements concentrated in the middle ranks, and consistently improves over ORU across most of the informative spectrum. Both curves approach zero at higher ranks, indicating that our method strengthens informative discriminative directions rather than amplifying the less informative tail. Overall, these results demonstrate that our method improves both class-level separation and the distribution of discriminative information across feature directions.

\subsection{Computational Efficiency}

We evaluate the training throughput of different residual updates on Tiny-ImageNet using a single NVIDIA RTX A6000 GPU. As shown in Table~\ref{tab:computational_efficiency}, our method achieves 3468.09 and 668.01 images/s on ViT-S and ViT-B, which are only 0.97\% and 1.17\% lower than ORU, respectively. On ResNetV2-34 and ResNetV2-50, our method achieves $590.66$ and 249.41 images/s, corresponding to throughput reductions of 1.46\% and 1.87\% compared with ORU. These results show that the representation-dependent Riemannian metric introduces only limited additional computational overhead while consistently improving classification accuracy.

\begin{table}[t]
\centering
\caption{
Training throughput (images/s) on Tiny-ImageNet. All methods use the same experimental settings.
}
\label{tab:computational_efficiency}
\begin{tabular}{lccc}
\toprule
\textbf{Architecture}
& \textbf{Linear}
& \textbf{ORU}
& \textbf{Ours} \\
\midrule
ViT-S
& 3618.70
& 3502.21
& 3468.09 \\

ViT-B
& 698.74
& 675.95
& 668.01 \\

ResNetV2-34
& 661.62
& 599.44
& 590.66 \\

ResNetV2-50
& 297.77
& 254.16
& 249.41 \\
\bottomrule
\end{tabular}
\end{table}

\section{Conclusion}
In this paper, we revisited residual learning from the perspective of feature geometry and information inheritance. We proposed Riemannian Orthogonal Residual (ROR) with radial forgetting. ROR defines residual orthogonality under a representation-dependent geometry, allowing the residual branch to focus on directions that are complementary to the shortcut feature. Radial forgetting further regulates the strength of inherited information across depth, stabilizing training while enhancing the expressive capacity of deeper blocks. Extensive experiments across convolutional and Transformer architectures demonstrate that the proposed method consistently improves classification performance and enhances representational capacity. We believe that our method has broad potential for deep architectures.

\section*{Acknowledgments}
The work is supported by Strategic Priority Research Program of the Chinese Academy of Sciences (Grant XDB0930000), Guangdong Provincial Key Laboratory of Multimodality Non-Invasive Brain-Computer Interfaces (Grant No.2024B1212010010), the Natural Science Foundation of China (U2441241, 62536002, U24A20331), and Beijing Natural Science Foundation (L251005).

\bibliography{aaai2027}

\end{document}


\maketitle

\appendix

\section{Datasets and Experimental Settings}
\textbf{Datasets and Architectures.}
We evaluate the proposed residual formulation on four image classification benchmarks: CIFAR-10, CIFAR-100~\cite{krizhevsky2009learning}, Tiny-ImageNet~\cite{le2015tiny}, and ImageNet-1k~\cite{deng2009imagenet}. CIFAR-10 and CIFAR-100 each contain 60,000 $32\times32$ images, including 50,000 training images and 10,000 validation images. CIFAR-10 is organized into 10 classes, whereas CIFAR-100 contains 100 classes. Tiny-ImageNet contains 110,000 $64\times64$ images, including 100,000 training images and 10,000 validation images, divided into 200 classes. ImageNet-1k provides a substantially larger and more diverse benchmark, consisting of 1,000 object categories and approximately 1.33 million $224\times224$ images, of which about 1.28 million are used for training and 50,000 for validation. Together, these datasets allow us to evaluate the proposed residual update across different image resolutions, dataset scales, and classification difficulties. Moreover, we conduct experiments on both convolutional and Transformer architectures to examine the general applicability of the proposed formulation across different network families. Specifically, we use ResNetV2-18, ResNetV2-34, ResNetV2-50, and ResNetV2-101 as convolutional backbones~\cite{he2016identity}, and ViT-S and ViT-B as Transformer backbones~\cite{dosovitskiy2020image}. For ImageNet-1k, we primarily report results using ViT architectures to evaluate the proposed method under large-scale Transformer training.

\begin{table*}[ht]
\centering
\caption{
Training configurations for ViT models.
All residual formulations use the same settings for each model--dataset pair.
}
\label{tab:vit_training_config}

\begin{tabular}{llcccc}
\toprule
\textbf{Category}
& \textbf{Hyperparameter}
& \textbf{CIFAR-10}
& \textbf{CIFAR-100}
& \textbf{Tiny-ImageNet}
& \textbf{ImageNet-1k} \\
\midrule

\multirow{7}{*}{Optimization}
& Training epochs
& 300 & 300 & 300 & 300 \\

& Batch size
& 1024 & 1024 & 1024 & 4096 \\

& Initial learning rate
& $1\times10^{-3}$
& $1\times10^{-3}$
& $5\times10^{-4}$
& $5\times10^{-4}$ \\

& Minimum learning rate
& 0
& 0
& $5\times10^{-5}$
& $5\times10^{-5}$ \\

& Optimizer
& \multicolumn{4}{c}{
Adam, $(\beta_1,\beta_2)=(0.9,0.999)$
} \\

& Weight decay
& $1\times10^{-4}$
& $1\times10^{-4}$
& $1\times10^{-4}$
& $1\times10^{-4}$ \\

& Learning-rate schedule
& \multicolumn{4}{c}{
Cosine decay with a 10-epoch linear warm-up
} \\
\midrule

\multirow{4}{*}{
\makecell[l]{Input and\\Preprocessing}
}
& Input resolution
& $32\times32$
& $32\times32$
& $64\times64$
& $224\times224$ \\

& Patch size
& $4\times4$
& $4\times4$
& $8\times8$
& $16\times16$ \\

& Random crop
& \makecell[c]{Padding $=4$}
& \makecell[c]{Padding $=4$}
& \makecell[c]{
Scale $(0.8,1.0)$\\
Ratio $(0.75,1.33)$
}
& \makecell[c]{
Scale $(0.08,1.0)$\\
Ratio $(0.75,1.33)$
} \\

& Normalization
& \multicolumn{4}{c}{
Dataset-specific channel-wise mean and standard deviation
} \\
\midrule

\multirow{6}{*}{
\makecell[l]{Augmentation and\\Regularization}
}
& Horizontal flipping
& \multicolumn{4}{c}{$p=0.5$} \\

& Color jitter
& \multicolumn{4}{c}{
Brightness, contrast, and saturation $=0.4$; hue $=0.1$
} \\

& MixUp / CutMix
& \multicolumn{4}{c}{
MixUp $\alpha=0.8$, probability $=1.0$;
CutMix $\alpha=1.0$
} \\

& Label smoothing
& \multicolumn{4}{c}{$0.1$} \\

& Random erasing
& \multicolumn{4}{c}{
$p=0.25$, scale $(0.02,0.33)$, ratio $(0.3,3.3)$
} \\

& RandAugment $(N,M)$
& $(9,5)$
& $(9,5)$
& $(9,5)$
& $(9,9)$ \\
\bottomrule
\end{tabular}%

\end{table*}

\begin{table*}[h!]
\centering
\caption{
Training configurations for ResNetV2 models.
All residual formulations use the same settings for each model--dataset pair.
}
\label{tab:resnet_training_config}

\begin{tabular}{llccc}
\toprule
\textbf{Category}
& \textbf{Hyperparameter}
& \textbf{CIFAR-10}
& \textbf{CIFAR-100}
& \textbf{Tiny-ImageNet} \\
\midrule

\multirow{6}{*}{Optimization}
& Training epochs
& 200
& 200
& 200 \\

& Batch size
& 128
& 128
& 128 \\

& Initial learning rate
& $1\times10^{-1}$
& $1\times10^{-1}$
& $1\times10^{-1}$ \\

& Optimizer
& \multicolumn{3}{c}{
SGD with momentum $0.9$
} \\

& Weight decay
& $5\times10^{-4}$
& $5\times10^{-4}$
& $5\times10^{-4}$ \\

& Learning-rate schedule
& \multicolumn{3}{c}{
Step decay
} \\

\midrule

\multirow{3}{*}{
\makecell[l]{Input and\\Preprocessing}
}
& Input resolution
& $32\times32$
& $32\times32$
& $64\times64$ \\

& Random crop
& \makecell[c]{Padding $=4$}
& \makecell[c]{Padding $=4$}
& \makecell[c]{
Scale $(0.08,1.0)$\\
Ratio $(0.75,1.33)$
} \\

& Normalization
& \multicolumn{3}{c}{
Dataset-specific channel-wise mean and standard deviation
} \\

\midrule

\multirow{2}{*}{
\makecell[l]{Augmentation and\\Regularization}
}
& Horizontal flipping
& \multicolumn{3}{c}{$p=0.5$} \\

& Additional regularization
& \multicolumn{3}{c}{
No MixUp, CutMix, label smoothing, random erasing, or RandAugment
} \\

\bottomrule
\end{tabular}
\end{table*}

\textbf{Implementation Details.}
All experiments are conducted on a 40-core Intel(R) Xeon(R) Gold 6242R 3.10GHz CPU and four NVIDIA RTX A6000 GPUs under Ubuntu 20.04. As shown in Table~\ref{tab:vit_training_config} and Table~\ref{tab:resnet_training_config}, we adopt standard training configurations for each architecture family. ResNetV2 models are trained for 200 epochs using SGD with a batch size of $128$, whereas ViT models are trained for 300 epochs using Adam with batch sizes of $1024$ on CIFAR-10, CIFAR-100, and Tiny-ImageNet, and $4096$ on ImageNet-1k. For ImageNet-1k, all ViT models are trained from scratch without external pre-training. For deeper networks, such as ViT-B or ResNet-101, we set $\alpha_{min} = 0.9$. The same regularization and data augmentation settings are applied to all residual formulations so that performance differences primarily reflect the residual update mechanism.

\section{Computation of Discriminative Representation Metrics}
\label{app:representation_metrics}

\textbf{Common setup.}
All representation analyses are conducted on CIFAR-100 using ViT-S and the same evaluation set. Unless otherwise specified, metrics are computed from the final CLS representation immediately before the classification head. Let $\{(z_i,y_i)\}_{i=1}^{N}$ denote the extracted features and labels, where $z_i\in\mathbb{R}^{d}$ and $y_i\in\{1,\ldots,C\}$. Let $\mathcal{I}_c=\{i:y_i=c\}$ and $n_c=|\mathcal{I}_c|$. The class mean and global mean are defined as
\begin{equation}
\mu_c
=
\frac{1}{n_c}
\sum_{i\in\mathcal{I}_c} z_i,
\qquad
\mu
=
\frac{1}{N}
\sum_{i=1}^{N} z_i.
\label{eq:analysis_feature_means}
\end{equation}

The same samples and feature extraction procedure are used for Linear, ORU,
and our method.

\textbf{Feature--Label CKA.}
We measure the alignment between learned features and class labels using
linear centered kernel alignment (CKA)~\cite{kornblith2019similarity}.
Let $X\in\mathbb{R}^{N\times d}$ contain the feature vectors and let
$Y\in\mathbb{R}^{N\times C}$ be the one-hot label matrix. We center both
matrices across samples:
\begin{equation}
H
=
I_N-\frac{1}{N}\mathbf{1}\mathbf{1}^{\top},
\qquad
X_c=HX,
\qquad
Y_c=HY.
\end{equation}

Feature--Label CKA is then computed as

\begin{equation}
\operatorname{CKA}(X,Y)
=
\frac{
\left\|X_c^{\top}Y_c\right\|_F^2
}{
\left\|X_c^{\top}X_c\right\|_F
\left\|Y_c^{\top}Y_c\right\|_F
}.
\label{eq:feature_label_cka}
\end{equation}

The reported Feature--Label CKA is evaluated using the final CLS
representation immediately before the classification head. A higher value
indicates stronger alignment between the learned representation and the
class-label structure.

\textbf{Final MLP CKA Gain.}
To quantify the feature refinement introduced by the final MLP residual
update, we compute Feature--Label CKA immediately before and after the MLP in
the final Transformer block. Let $X_{\mathrm{pre}}$ and
$X_{\mathrm{post}}$ denote these two representations. The Final MLP CKA Gain
is defined as
\begin{equation}
\Delta_{\mathrm{MLP}}^{\mathrm{CKA}}
=
\operatorname{CKA}
\left(
X_{\mathrm{post}},Y
\right)
-
\operatorname{CKA}
\left(
X_{\mathrm{pre}},Y
\right).
\label{eq:final_mlp_cka_gain}
\end{equation}

A positive value indicates that the final MLP update increases the alignment
between the learned features and the class labels.

\textbf{Within-Class and Between-Class Scatter.}
Following Fisher discriminant analysis~\cite{fisher1936use}, we define the
within-class and between-class scatter matrices as
\begin{equation}
S_W
=
\frac{1}{N}
\sum_{c=1}^{C}
\sum_{i\in\mathcal{I}_c}
\left(z_i-\mu_c\right)
\left(z_i-\mu_c\right)^{\top},
\label{eq:within_class_scatter}
\end{equation}
and
\begin{equation}
S_B
=
\frac{1}{N}
\sum_{c=1}^{C}
n_c
\left(\mu_c-\mu\right)
\left(\mu_c-\mu\right)^{\top}.
\label{eq:between_class_scatter}
\end{equation}

Here, $S_W$ measures feature variation within individual classes, whereas
$S_B$ measures variation among class means.

For computations involving matrix inversion or generalized eigendecomposition,
we apply scale-normalized ridge regularization:
\begin{equation}
\bar{\sigma}_W^2
=
\frac{\operatorname{tr}(S_W)}{d},
\qquad
\widetilde{S}_W
=
S_W
+
\gamma\bar{\sigma}_W^2 I_d,
\label{eq:fisher_regularization}
\end{equation}
where $\gamma=10^{-3}$ in all reported experiments.

\textbf{Fisher Trace Ratio.}
The global Fisher Trace Ratio measures the total between-class variation
relative to the total within-class variation:
\begin{equation}
J_{\mathrm{trace}}
=
\frac{
\operatorname{tr}(S_B)
}{
\operatorname{tr}(S_W)
}.
\label{eq:fisher_trace_ratio}
\end{equation}

This criterion follows the trace-ratio view of discriminant analysis~\cite{nie2008trace}. A larger value indicates stronger between-class variation relative to within-class variation.

\textbf{Fisher Eigenvalue Sum.}
We characterize discriminative strength across feature directions through the generalized eigenvalue problem
\begin{equation}
S_B v_r
=
\lambda_r
\widetilde{S}_W v_r,
\label{eq:fisher_generalized_eigenproblem}
\end{equation}
where the generalized eigenvalues are sorted in descending order. Equivalently, they are the eigenvalues of the symmetric whitened matrix
\begin{equation}
\widetilde{S}_W^{-1/2}
S_B
\widetilde{S}_W^{-1/2}.
\end{equation}
Since $\operatorname{rank}(S_B)\leq C-1$, we consider
\begin{equation}
R
=
\min(d,C-1)
\end{equation}
ranked eigenvalues,
\begin{equation}
\lambda_1
\geq
\lambda_2
\geq
\cdots
\geq
\lambda_R
\geq
0.
\end{equation}

Eigenvalues beyond the effective discriminative rank are zero. Therefore, CIFAR-100 contains at most $99$ nonzero discriminative directions. The Fisher Eigenvalue Sum is computed as
\begin{equation}
J_{\mathrm{eig}}
=
\sum_{r=1}^{R}\lambda_r.
\label{eq:fisher_eigenvalue_sum}
\end{equation}

A larger value indicates greater aggregate class-separation strength across the discriminative subspace.

\textbf{Class-Wise One-vs-Rest Fisher Separation.}
For each class $c$, we first compute the mean representation of all remaining classes:
\begin{equation}
\mu_{\neg c}
=
\frac{1}{N-n_c}
\sum_{i\notin\mathcal{I}_c}z_i.
\end{equation}

The one-vs-rest Fisher separation of class $c$ under the shared regularized within-class scatter is defined as
\begin{equation}
J_c^{\mathrm{OvR}}
=
\left\|
\widetilde{S}_W^{-1/2}
\left(
\mu_c-\mu_{\neg c}
\right)
\right\|_2^2.
\label{eq:classwise_fisher}
\end{equation}

Equivalently,
\begin{equation}
J_c^{\mathrm{OvR}}
=
\left(
\mu_c-\mu_{\neg c}
\right)^{\top}
\widetilde{S}_W^{-1}
\left(
\mu_c-\mu_{\neg c}
\right).
\end{equation}

This quantity measures the covariance-normalized separation between class $c$ and the aggregate mean of all remaining classes using the shared within-class scatter. The class-wise violin plot contains one value for each of the $C=100$ classes.

\textbf{Rank-Wise Fisher-Eigenvalue Gain.}
To compare the discriminative spectra of two methods, we compute the rank-wise log gain
\begin{equation}
\Delta_r(A,B)
=
\log\left(1+\lambda_r^{A}\right)
-
\log\left(1+\lambda_r^{B}\right),
\label{eq:rankwise_fisher_gain}
\end{equation}
where $A$ denotes Ours and $B$ denotes either Linear or ORU. The natural logarithm compresses the dynamic range of the Fisher eigenvalues while remaining well defined when an eigenvalue is zero. A positive value indicates that Ours has a larger $r$-th ranked generalized Fisher eigenvalue than the compared method.

The dotted horizontal line in the rank-wise plot represents the mean log gain:
\begin{equation}
\overline{\Delta}(A,B)
=
\frac{1}{R}
\sum_{r=1}^{R}
\Delta_r(A,B).
\label{eq:mean_rankwise_gain}
\end{equation}

\section{Additional Comparisons}

\subsection{Comparison with Residual Scaling Methods}

To investigate the effectiveness of radial forgetting in metric-orthogonal residual updates, we compare it with existing scaling methods, including ReZero~\cite{bachlechner2021rezero}, LayerScale~\cite{touvron2021going}, and LayerNorm Scaling (LNS)~\cite{sun2026curse}. We combine each scaling method with ROR and conduct
experiments on CIFAR-100 using ViT-S.

\begin{table}[t]
\centering
\caption{Comparison of residual scaling methods combined with ROR on CIFAR-100 using ViT-S.}
\label{tab:scaling_comparison}
\begin{tabular}{lc}
\toprule
\textbf{Method} & \textbf{Accuracy (\%)} \\
\midrule
ROR              & 74.45 \\
ROR + ReZero     & 73.73 \\
ROR + LayerScale & 73.88 \\
ROR + LNS        & 74.06 \\
ROR + RF         & \textbf{74.81} \\
\bottomrule
\end{tabular}
\end{table}

As shown in Table~\ref{tab:scaling_comparison}, combining ROR with ReZero, LayerScale, or LNS results in lower accuracy than ROR alone. In contrast, radial forgetting improves accuracy from 74.45\% to 74.81\%. These results suggest that radial forgetting is particularly compatible with metric-orthogonal updates, as it regulates the relative influence of shortcut features and orthogonal updates.

\subsection{Comparison with Alternative Metric Constructions}

To investigate the effectiveness of our metric construction, we compare it with several alternatives, including learnable metric parameters ($q$, $\rho$, and $\omega$), a learnable diagonal metric, and a covariance-based metric. Experiments are conducted on CIFAR-100 using ViT-S without radial forgetting to isolate the effect of metric construction.

\begin{table}[t]
\centering
\caption{Comparison of different metric constructions on CIFAR-100 using ViT-S.}
\label{tab:metric_comparison}
\begin{tabular}{lc}
\toprule
\textbf{Metric construction} & \textbf{Accuracy (\%)} \\
\midrule
Euclidean metric (ORU)      & 73.86 \\
Learnable metric parameters & 74.01 \\
Learnable diagonal metric   & 73.75 \\
Covariance-based metric     & 73.63 \\
Ours                        & \textbf{74.45} \\
\bottomrule
\end{tabular}
\end{table}

\begin{table*}[t]
\centering
\caption{Statistical significance analysis of our method against ORU. Bold $p$-values indicate statistical significance after Holm correction.}
\label{tab:statistical_significance}
\begin{tabular}{llccc}
\toprule
\textbf{Architecture} & \textbf{Dataset} & \textbf{Accuracy Gain (\%)} & \textbf{$p$-value} & \textbf{Holm-adjusted $p$-value} \\
\midrule
\multirow{4}{*}{ViT-S}
& CIFAR-10      & +0.25 & 0.1107 & 0.3322 \\
& CIFAR-100     & +0.95 & 0.0009 & \textbf{0.0118} \\
& Tiny-ImageNet & +1.80 & 0.0028 & \textbf{0.0312} \\
& ImageNet-1k   & +0.92 & 0.0097 & 0.0681 \\
\midrule
\multirow{4}{*}{ViT-B}
& CIFAR-10      & +0.71 & $1.17\times10^{-5}$ & \textbf{0.0002} \\
& CIFAR-100     & +0.66 & 0.0348 & 0.1394 \\
& Tiny-ImageNet & +0.89 & 0.0083 & 0.0661 \\
& ImageNet-1k   & +1.28 & $7.79\times10^{-6}$ & \textbf{0.0001} \\
\midrule
\multirow{3}{*}{ResNetV2-18}
& CIFAR-10      & +0.29 & 0.0051 & 0.0508 \\
& CIFAR-100     & +0.47 & 0.0156 & 0.0935 \\
& Tiny-ImageNet & +0.19 & 0.1992 & 0.3984 \\
\midrule
\multirow{3}{*}{ResNetV2-34}
& CIFAR-10      & +0.10 & 0.2265 & 0.3984 \\
& CIFAR-100     & +0.18 & 0.0008 & \textbf{0.0118} \\
& Tiny-ImageNet & +1.92 & $1.62\times10^{-5}$ & \textbf{0.0003} \\
\midrule
\multirow{3}{*}{ResNetV2-50}
& CIFAR-10      & +0.71 & 0.0009 & \textbf{0.0118} \\
& CIFAR-100     & +1.47 & $4.52\times10^{-6}$ & $\mathbf{9.03\times10^{-5}}$ \\
& Tiny-ImageNet & +1.86 & $7.03\times10^{-6}$ & \textbf{0.0001} \\
\midrule
\multirow{3}{*}{ResNetV2-101}
& CIFAR-10      & +0.65 & 0.0004 & \textbf{0.0057} \\
& CIFAR-100     & +0.46 & 0.0171 & 0.0935 \\
& Tiny-ImageNet & +0.71 & 0.0052 & 0.0508 \\
\bottomrule
\end{tabular}
\end{table*}

As shown in Table~\ref{tab:metric_comparison}, our metric achieves the highest accuracy among all evaluated metric constructions. Moreover, the covariance-based metric reduces training throughput by 35.89\% compared with ours. Since our objective is to mitigate magnitude dominance in orthogonal projection, explicitly modeling cross-channel correlations is not essential. These results demonstrate the effectiveness and computational efficiency of our multiscale magnitude-based metric construction.

\section{Statistical Significance Analysis}

To further assess the reliability of the improvements over ORU, we perform two-sided Welch's $t$-tests across all 20 model--dataset pairs reported in the main results. The tests are based on the reported means and standard deviations over five independent runs for each method. We further apply Holm correction to account for multiple comparisons, with a significance level of $0.05$. The reported $p$-values are approximate due to rounding of the summary statistics.

As shown in Table~\ref{tab:statistical_significance}, our method achieves higher mean accuracy than ORU across all 20 model--dataset pairs, with statistically significant improvements in 17 cases before correction and 10 cases after Holm correction. These results provide further statistical support for the effectiveness of our method across different architectures and datasets.

\section{Extension to Language Modeling}

To further examine the generality of our method beyond image classification, we extend the proposed residual formulation to language modeling. We conduct experiments on the TinyStories dataset using the babyGPT architecture~\cite{das2026gompertz} and compare our method with Linear and ORU in terms of perplexity.

\begin{table}[t]
\centering
\caption{Language modeling results on TinyStories using babyGPT. Lower perplexity indicates better performance.}
\label{tab:language_modeling}
\begin{tabular}{lc}
\toprule
\textbf{Residual Update} & \textbf{Perplexity} ($\downarrow$) \\
\midrule
Linear & 4.4690 \\
ORU    & 4.4486 \\
Ours   & \textbf{4.3732} \\
\bottomrule
\end{tabular}
\end{table}

As shown in Table~\ref{tab:language_modeling}, our method achieves a perplexity of 4.3732, outperforming Linear and ORU by 0.0958 and 0.0754, respectively. These results suggest that the proposed residual formulation is also effective in language modeling, further highlighting its potential applicability beyond vision tasks.

\bibliography{aaai2027}